%% file: paper.tex
\documentclass{article}

\usepackage{microtype}
\usepackage{graphicx}
\usepackage{subcaption}
\usepackage{booktabs} %

\usepackage{amsmath}

\usepackage{hyperref}

\usepackage{xcolor}

\usepackage[preprint]{icml2027}

\icmltitlerunning{Keys Before Queries}

\makeatletter
\@ifpackagewith{icml2027}{preprint}{%
  \newcommand{\preprintemails}{%
    \par\begingroup\centering\small\ttfamily
    \href{mailto:mfream@cmu.edu}{mfream@cmu.edu}\quad
    \href{mailto:sunac@cmu.edu}{sunac@cmu.edu}\quad
    \href{mailto:beckmann@cs.cmu.edu}{beckmann@cs.cmu.edu}\quad
    \href{mailto:blucia@andrew.cmu.edu}{blucia@andrew.cmu.edu}\par
    \icmlcorrespondingauthor{Mitchell Fream}{mfream@cmu.edu}
    \icmlcorrespondingauthor{Sun A Cho}{sunac@cmu.edu}
    \endgroup}%
}{\newcommand{\preprintemails}{}}
\makeatother

\begin{document}

\twocolumn[
\icmltitle{Keys Before Queries: Predicting Key Importance for Long-Context LLM Inference}

\begin{icmlauthorlist}
\icmlauthor{Mitchell Fream}{cmu}
\icmlauthor{Sun A Cho}{cmu}
\icmlauthor{Nathan Beckmann}{cmu}
\icmlauthor{Brandon Lucia}{cmu}
\end{icmlauthorlist}
\preprintemails

\icmlaffiliation{cmu}{Carnegie Mellon University, Pittsburgh, PA, USA}

\icmlkeywords{Sparse Attention, KV Cache, Long-Context Inference}

\vskip 0.3in
]

\printAffiliationsAndNotice{}

\begin{abstract}
\input{abstract.tex}
\end{abstract}

\input{1_intro.tex}

\input{2_background.tex}

\input{3_psa.tex}
\input{4_experimental_setup.tex}

\input{5_results.tex}
\input{6_conclusion.tex}

\bibliography{refs}
\bibliographystyle{icml2027}

\appendix
\input{7_appendix.tex}

\end{document}

%% file: abstract.tex
Long-context language-model inference is increasingly limited by the
bandwidth and capacity required for the key--value (KV) cache.
Many sparse-attention methods rely on the current query to determine
which keys to fetch, placing selection on the critical path of attention.
We present Predictive Sparse Attention (PSA), a post-training method
that predicts which keys to fetch before the query is available.
PSA uses the pre-softmax attention scores of one layer to predict those
of the next, allowing the GPU to prefetch selected keys from host memory
while the previous layer is still executing.
Small predictors trained on 16K-token windows generalize to contexts
of up to 128K tokens without changing the language model's weights.
On Gemma~4 31B at a 32K context on one H100, PSA with the KV cache in
host memory achieves 1.6$\times$ the best decoding throughput of dense
attention with the cache in GPU memory, while keeping average scores
on RULER and HELMET within 1.2 points of dense attention.

%% file: 1_intro.tex
\section{Introduction}

Large language models (LLMs) now support applications ranging from document
analysis to code generation and agentic workflow, increasing demands on  
inference systems.
Transformer-based models in particular require high memory bandwidth to generate each output token.
This bandwidth is divided between reading model weights and reading entries from
the key-value (KV) cache. 
Despite their effectiveness, transformers use memory bandwidth inefficiently:
many of the keys and values read from the KV cache receive near-zero attention
and have negligible effect on the resulting output.
Existing work has recognized this inefficiency and tried to improve it.
Mixture of Experts~\cite{jacobs1991adaptive,shazeer2017outrageously}, for example,
observes that weights can be used more efficiently by training a router to select 
which subset of a layer is relevant to a given token.
Existing attention strategies,
such as top-p attention~\cite{lin2025twilight},
sparsify value fetch within the KV cache, 
again based on the observation that not all values are equally useful.
Quantization similarly exploits redundancy in the representation of weights,
keys, and values, reducing their precision while attempting to preserve the
information most important to model quality~\cite{frantar2023gptq,liu2024kivi}.
Sparsifying key fetch is more difficult. 
A key's attention score depends on the current query. 
Selectors such as Quest~\cite{tang2024questqueryawaresparsityefficient} and the DeepSeek
Sparse Attention indexer~\cite{deepseekai2025deepseekv32pushingfrontieropen}
use information from the current layer to rank pages or tokens.
If the KV cache resides in host memory, waiting for the current layer
to select keys puts the selection on the critical path, leaving less time to fetch them.
\emph{Can we predict which keys to fetch before the query is available?}
We observe that the pre-softmax attention scores computed by one layer
already contain information about which keys the next layer will need.
We exploit this observation in Predictive Sparse Attention (PSA),
a post-training method for sparsifying key fetch in existing dense and sparse models.
For each query--key pair, a small predictor uses the scores from the
previous layer to estimate the current layer's pre-softmax scores.
Based on the estimates, PSA selects and prefetches keys before the current layer's 
query is available, overlapping key fetches with the remaining computation of 
the previous layer. 
Once the query is available, the
model computes the true attention scores for the selected keys.
These few selected keys and values constitute 74.5\% at a 12.5\% budget on Gemma~4 31B at a 32K context
of the total attention mass,
compared to the original model's computation. 
On Gemma~4 31B at a 32K context, PSA with the KV cache in host memory achieves
1.6$\times$ the best decoding throughput of dense attention with the cache in GPU
memory, with average scores on RULER and HELMET within 1.2 points of dense attention.
In this work, we characterize the opportunity for sparsification in
existing models and measure the trade-off between the fraction of the
KV cache read and the resulting increase in model loss and loss in reasoning abilities.
We show that small predictors trained on 16K-token windows can predict
which keys matter at contexts of up to 128K tokens. 
Finally, we evaluate how reducing KV-cache reads affects task accuracy and decoding throughput.

%% file: 2_background.tex
\section{Background}
\label{sec:background}

\subsection{Attention and the KV cache}
To generate a token, each attention layer reads the keys and values of all 
previous tokens to compare with the token's query and to compute a weighted 
sum of their values~\cite{vaswani2017attention}.
\begin{equation}
  \mathbf o_h = \sum_{j=1}^{n} \mathrm{softmax}_j\bigl(s_h\bigr)(j)\,\mathbf v_h(j),
  \qquad 
  s_h(j) = \frac{\mathbf q_h^{\top}\mathbf k_h(j)}{\sqrt d}.
\end{equation}
Keys and values in the KV cache are read for every new token generated, 
so the KV cache's size and bandwidth are a growing bottleneck for large models with long contexts.
On top of this, the KV cache needs to share the local GPU memory with the model's weights, 
which are also growing in size. 
Given this, the KV cache is competing for memory bandwidth and capacity with the model's weights.
Recently, many models have adopted attention schemes to address this problem, summarized in Table~\ref{tab:designs}.
\subsection{Existing strategies for reducing KV-cache cost}
\paragraph{Smaller entries} 
Multi-query attention (MQA)~\cite{shazeer2019fasttransformerdecodingwritehead} and grouped-query attention (GQA)~\cite{ainslie2023gqa} 
reduce the number of keys and values stored in the KV cache by having multiple query heads share a single key/value head.
Multi-head Latent Attention (MLA)~\cite{deepseekv2} reduces the size of each key and 
value by having each token cache a single compressed latent from which all heads 
reconstruct their keys and values.
Each token then costs fewer bytes, but every token is still read for every new token generated; 
especially as the model and context grow, the KV cache's bandwidth remains a bottleneck.
\paragraph{Local attention} 
A sliding-window layer attends only to the last $w$ tokens~\cite{beltagy2020longformerlongdocumenttransformer}. 
Its read stays constant despite the context growing, but it misses the potential long-range dependencies.
\paragraph{Linear attention}
Linear attention~\cite{choromanski2022rethinkingattentionperformers} approximates the softmax 
with a kernel function, allowing the attention to be computed in linear time and space.
Similar to local attention, the cost per token becomes constant, but the approximation can degrade quality.
\paragraph{Sparse attention}
Sparse attention retains the full KV cache but reads only a subset of its
entries for each query. If every key were read and scored, selecting the $k$
largest true scores would give the exact top-$k$ set:
\begin{equation}
  S_{h,k}^{\star} = \operatorname{TopK}_{j}
  \left(\frac{\mathbf q_h^{\top}\mathbf k_h(j)}{\sqrt d}\right).
\end{equation}
Exact top-$k$ avoids reading values outside $S_{h,k}^{\star}$, but it cannot
avoid reading the keys needed to calculate those scores. Practical sparse
attention methods therefore use a cheaper selector to approximate this set.
Some recent models are pretrained with a learned sparse-attention
selector~\cite{deepseekai2025deepseekv32pushingfrontieropen}, while dense models
can also be sparsified after training
~\cite{tang2024questqueryawaresparsityefficient,lee2024infinigenefficientgenerativeinference}.
Quest uses the current query and per-page bounds to identify promising pages of
keys, while DeepSeek Sparse Attention scores every cached token with a learned
index. Both reduce the number of full keys and values read, but selection
depends on the \emph{current query and additional metadata that grows with the
context.} 
Consequently, selection cannot begin until the layer's query is
available.
PSA instead predicts a layer's important keys from attention scores already
produced by an earlier layer. 
Selection can therefore begin before the current
layer computes its query and requires no additional per-token index.
\subsection{Why attention may be predictable across layers}
Residual connections link the hidden states of consecutive layers. Because
keys, queries, and values are projected from these hidden states, attention
calculations in nearby layers can remain correlated. Language provides another
source of persistence: a token that is salient in one layer---for example, a
recent proper noun---may remain useful to several heads and layers for related
reasons. These observations motivate using attention scores from an earlier
layer to predict which keys a later layer will need.

\begin{table}[t]
    \centering\small
    \caption{What each attention design reads per layer to generate one token at
    context length $n$.}
    \label{tab:designs}
    \setlength{\tabcolsep}{3pt}
    \begin{tabular}{@{}lll@{}}
    \toprule 
    Design & Read per generated token & Growth with $n$ \\
    \midrule
    Full attention & all $n$ keys and values      & linear \\
    GQA, MLA       & all $n$, fewer bytes each    & linear \\
    Local          & last $w$ tokens              & constant \\
    Linear         & fixed-size state             & constant \\
    Sparse (DSA)   & $k$ tokens plus an index     & index is linear \\
    \bottomrule
    \end{tabular} 
\end{table}
\subsection{Full attention remains the bottleneck}
Local and linear layers are cheap but lose information from the full context. 
To counter this, new models such as Gemma~4 31B~\cite{gemmateam2026gemma4} and Muse Glimmer 30B~\cite{abtahizadeh2026museglimmer} have local attention layers 
but also still retain full-attention layers. Kimi Linear uses one full-attention layer 
for every three linear attention layers~\cite{kimiteam2025kimilinearexpressiveefficient}.
Despite these new attention schemes, full attention remains the bottleneck for large models 
with long contexts. For instance, in Gemma~4 31B, the local layers account for 
38\% of the cache read at a 32K context but only 14\% at 128K, 
because the full-attention layers account for the rest. 
Reducing that remainder requires choosing which keys to read, ideally before the 
layer's query is available and without another per-token index. 
The next section shows that the previous layer's attention already provides enough 
information to do so.

%% file: 3_psa.tex
\section{Predictive Sparse Attention}
\label{sec:architecture}

Predictive Sparse Attention (PSA) predicts which keys to fetch before
the current layer computes its query. To do so, PSA uses the pre-softmax
attention scores of one layer to predict those of the next. This lets
it begin fetching keys while the previous layer is still executing.
We train small predictors and leave the language model's weights unchanged.
Throughout, a \emph{cell} is a pair consisting of a query token $i$ and
a key token $j$ that it can attend to ($j \leq i$).
Each query head computes one score per cell in dense attention.

\subsection{Predictive Sparse Attention Intuition}
\begin{figure}[t]
  \centering
  \includegraphics[width=0.8\linewidth]{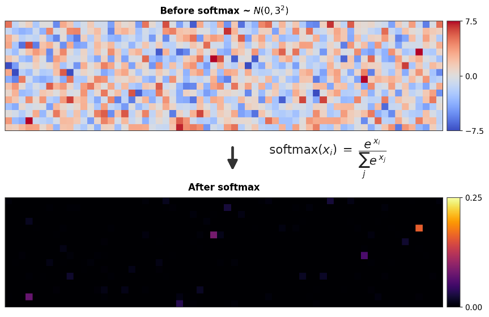}
  \caption{Softmax can concentrate most of the attention weight on a
  small number of keys. The scores shown are random and illustrative.}
  \label{fig:softmax}
\end{figure}

For a given query, a small number of keys can account for most of the
attention weight. The softmax operation amplifies differences between
scores, so a key with a much lower score than the maximum receives
little weight (Figure~\ref{fig:softmax}).
For a fixed query and head $h$, let $s_h(j)$ be the pre-softmax score
of key $j$. If a set $S$ contains the keys that account for most of
the attention weight, we can approximate the attention output by
\begin{equation}
  \mathbf{o}_h \approx
  \sum_{j \in S}
  \frac{\exp(s_h(j))}{\sum_{r \in S}\exp(s_h(r))}
  \,\mathbf{v}_h(j).
\end{equation}
Skipping entries redistributes their weight among the entries that
are kept. The resulting error depends on how much attention the
skipped entries held and how their values differ from those retained.

Choosing $S$ from the true scores would require reading every key.
PSA instead \emph{predicts} which keys will receive high scores \emph{before}
fetching them.

\subsection{The Predictors}
\label{sec:predictors}
We train one predictor for each layer to which we apply PSA.
In models that interleave full and sliding-window attention layers,
each predictor uses the previous layer of the same type.
The first layer of each type has no predecessor and uses its original
attention mechanism. We denote consecutive layers of the same type
by $L-1$ and $L$.
For each cell $(i,j)$, the predictor takes the $H$ available
pre-softmax attention scores from layer $L-1$, one per query head,
and predicts the $H$ pre-softmax attention scores that layer $L$
would compute for the same cell.
The predictor is an MLP with one hidden layer of width $3H$ and ReLU
activation. Each output can depend on all $H$ inputs, so we need not
match query heads across layers.

\begin{figure*}[t]
  \centering
  \includegraphics[width=\textwidth]{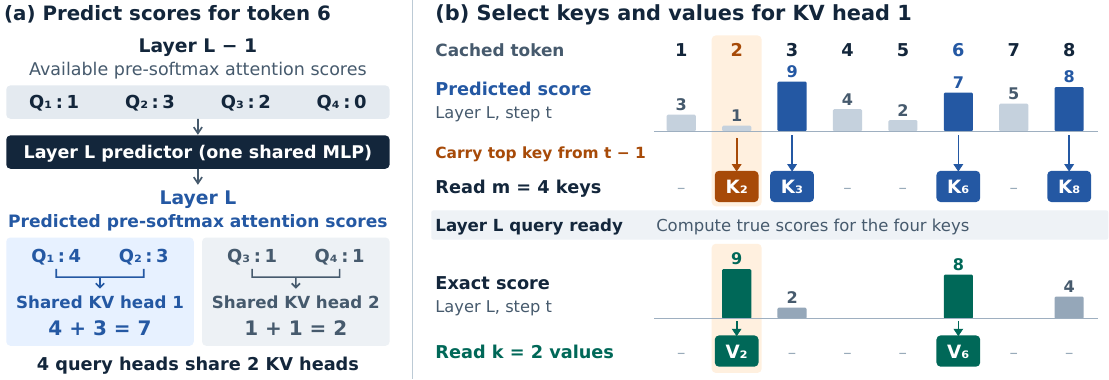}
  \caption{\textbf{Predictive Sparse Attention under grouped-query attention.}
  (a) PSA uses the available pre-softmax attention scores from layer
  $L-1$ to predict those of layer $L$ for each query--key pair.
  Summing the predictions within each KV group gives one ranking
  score per group for each cached token.
  (b) At step $t$, the first KV group carries over token~2 from step
  $t-1$ in the same layer and selects three more keys by predicted
  score. Once the query is available, PSA computes the true scores
  for the four candidates and fetches only $V_2$ and $V_6$.
  Scores and budgets are illustrative.}
  \label{fig:psa-selection}
\end{figure*}

Under grouped-query attention (GQA), several query heads share one
key/value (KV) head, but each still computes its own score.
We use a key's predicted pre-softmax score as an estimate of its
importance to a given query head. For each KV head, we sum these
estimates over the query heads that share it and use the sum to rank
keys for fetching. Each query head still computes its own attention
weights from the true scores of the retained keys.
Figure~\ref{fig:psa-selection}(a) illustrates this process for a model
with four query heads and two KV heads. For cached token~6, the
predictions of $Q_1$ and $Q_2$ sum to $7$ for the first KV head,
while those of $Q_3$ and $Q_4$ sum to $2$ for the second.
The same MLP processes all cells in a layer, so we can batch its
evaluation across cached tokens. For a model with $N$ full-attention
layers and no other layer types, PSA evaluates $N-1$ predictors per
cached token at each decode step.
On Qwen3-8B at a 32K context, storing the predictor's inputs and
outputs in FP32 would require 8.4\,MB per layer for one decode step,
compared with 134\,MB for that layer's BF16 keys and values.

\subsection{Selecting Keys and Values to Read}
\label{sec:gating}
Figure~\ref{fig:psa-selection}(b) illustrates how PSA uses these
predictions to select keys and values for the first KV head.
At each decode step, a KV group selects $m$ candidate keys before
layer $L$ computes its query. Once the query is available, the group
uses the true scores of these keys to select $k \leq m$ values.
\paragraph{Predicted candidate set}
Each group ranks the keys by the sum of its query heads' predicted
scores. PSA reserves part of the $m$ slots for keys carried over from
the previous decode step and fills the remaining slots with the
highest-ranked keys not already selected.
\paragraph{Temporal carry-over}
Keys that received high attention at one decode step may remain
important at the next step in the same layer.
For example, in Figure~\ref{fig:psa-selection}(b), the predictor
assigns token~2 the lowest score among all eight tokens.
Carry-over keeps token~2 in the candidate set, where it receives the
highest true score.
We carry over the keys that received the most attention among those
scored at the previous step. Their number follows a two-case heuristic:
1{,}024 keys when $k \geq 2{,}048$, and $k/4$ keys for smaller $k$, to
leave room for newly predicted keys. The number therefore drops from
1{,}024 to about 512 just below the threshold.
Carried keys count toward $m$ and may already reside in the GPU
cache. Section~\ref{sec:results-ablation} compares carrying over
1{,}024 keys with carrying over 32.
\paragraph{Exact refinement}
Once the query is available, PSA computes the true pre-softmax
scores for the $m$ candidate keys. It retains the best $k$ of
these keys and fetches their corresponding values.
The predictor need only include an important key among the $m$
candidates. Exact refinement can then correct errors in the
predicted ordering. For example, token~3 in
Figure~\ref{fig:psa-selection}(b) has the highest predicted score
but the lowest true score among the candidates, so PSA reads
$K_3$ and skips $V_3$.
Each query head applies softmax to its own true scores over the
retained keys. If a model stores the key and value as one vector,
fetching a key also fetches its value. In that case, we set $k=m$.
Section~\ref{sec:results-ablation} measures the benefit of exact
refinement at equal total bytes read.
\paragraph{Per-group budgets}
Some KV groups spread their attention over more keys than others.
We measure how many keys each group needs to cover 95\% of its
attention on a few training windows and divide the layer's read
budget in proportion to these counts. Ada-KV similarly adapts budgets
across the heads of a layer~\cite{feng2025adakv}.
The budget of the layer itself is not adapted: every gated layer reads
the same share of the context. Equal budgets across layers are common in
prior work, such as H2O~\cite{zhang2023h2oheavyhitteroracleefficient} and
SnapKV~\cite{li2024snapkv}, although PyramidKV~\cite{cai2025pyramidkv}
gives lower layers more. We leave distributing one budget over the
whole model to future work.
\paragraph{Short contexts}
At short contexts, a fixed fraction of the cache may leave too few
keys to preserve model quality. For BFCL and AIME, we therefore use
dense attention below 4{,}096 tokens, a 20\% read budget from
4{,}096 through 16{,}000 tokens, and a 12.5\% budget above that.
Appendix~\ref{app:min-context} reports how the minimum context
length varies across models and budgets.
\paragraph{Chained predictions}
For keys that layer $L$ reads, the next predictor receives layer
$L$'s true pre-softmax scores. For the remaining keys, it receives
the predicted scores instead.
Thus, a key skipped in one layer can still be selected in a later
layer, although prediction errors can also propagate through the
sequence of predictors.

\subsection{Training the Predictors}
\label{sec:training}
\label{sec:predictor-training}
Training on the previous layer's true scores alone is insufficient
because, at inference, a predictor also receives estimates from
earlier predictors. We therefore train the predictors in layer order
so that each learns from inputs produced by its predecessors.
\begin{enumerate}
  \item \textbf{Run the model.}
  We run the unmodified model on each 16K-token training window in
  a single forward pass. For each sampled cell, the $H$ true
  pre-softmax scores in layer $L$ serve as the targets for that
  layer's predictor.

  \item \textbf{Uniformly subsample the cells.}
  A 16K-token window contains about 134 million causal pairs,
  too many to store. Starting three quarters of the way through
  each window, we take 1{,}024 query rows and uniformly sample
  one million causal pairs from those rows.

  \item \textbf{Keep informative examples.}
  Most uniformly sampled pairs receive little attention.
  We record the mean and variance of each head's target scores over
  the uniform sample, then subsample to favor pairs with high target
  scores (Appendix~\ref{app:sampling}).

  \item \textbf{Fit each layer's predictor.}
  For each retained cell, we use the scores available from the
  preceding layer as input, including predictions where true
  scores are unavailable. We fit the predictor to the current
  layer's true scores using the settings in
  Section~\ref{sec:training-setup}.
  The loss includes a Smooth L1 error between predicted and true
  scores. Because step~3 favors high scores, this term alone can
  lead the predictor to overestimate scores. We add a
  Kullback--Leibler divergence term to keep the mean and variance
  of the predictions close to those recorded before subsampling
  in step~3.
  After training, we apply a per-head scale and shift to match
  the mean and spread of the predictions to those of the training
  targets. We store the recorded target statistics with the
  predictor before training the next layer's predictor.
\end{enumerate}

%% file: 4_experimental_setup.tex
\section{Experimental Setup}
\label{sec:setup}

\subsection{Models}
To test whether our approach is general, we ran experiments on five models
with different attention schemes and context windows
(Table~\ref{tab:models}).
Two are from 2026 and mix full and sliding-window attention; two use linear attention in
most layers, and one of them, Qwen4, is already sparse in the others; Qwen3 uses full
attention in every layer, and we use it for ablations.
\textbf{Every model is run with its original weights, without changes.}
\begin{table*}[htbp]
\centering
\small
\caption{The models. \emph{Params}: language-model parameters. \emph{Heads (Q / KV)}:
query heads and the key/value heads they share. \emph{Native context}: the
longest context the released model supports.
In Gemma4, full-attention layers store the key and value as one vector, so both are read together; 
and the sliding layers have 16 key/value heads.}
\label{tab:models}
\setlength{\tabcolsep}{3pt}
\begin{tabular}{@{}l r r c l r@{}}
\toprule
Model & Params & Layers & Heads (Q / KV) & Attention layers & Native
context \\
\midrule
Gemma 4 31B~\cite{gemmateam2026gemma4} & 30.7B & 60 & 32 / 4 & 10 full + 50 sliding
(1{,}024) & 256K \\
Muse Glimmer 30B~\cite{abtahizadeh2026museglimmer} & 27.9B & 52 & 32 / 2             & 13 full + 39 sliding
(2{,}048) & 128K \\
\midrule
Kimi Linear 48B~\cite{kimiteam2025kimilinearexpressiveefficient} & 48B (3B active) & 27 & 32 / 1 & 7 full + 20 linear & 1M \\
Qwen4-35B-A3B~\cite{qwen4-35ba3b} & 35B (3B active) & 40 & 16 / 2 & 10 indexed + 30 linear & 1M \\
\midrule
Qwen3-8B~\cite{qwen3} & 8.2B  & 36 & 32 / 8 & 36 full
& 32K  \\        
\bottomrule
\end{tabular}
\end{table*}
\subsection{Predictor Training Setup}
\label{sec:training-setup}
\label{sec:training-data}
Each model's predictors were trained with the recipe of
Section~\ref{sec:training}, on windows of 16K tokens 
(Table~\ref{tab:train-data}).
Due to the differences in attention layer architecture 
(Table~\ref{tab:models}), Qwen3 has a predictor for every
layer after the first; the other models have one for each
full-attention layer (in Qwen4, each indexed layer) after the first.
\paragraph{Training data}
We train the predictors on 16K-token windows sampled from 433 English
documents in LongBench-Pro~\cite{longbench-pro}. We hold out the remaining 76
documents (15\%) for evaluation, using a deterministic hash of each document's
text to assign documents to the two splits. Each window contains a contiguous
span from one document; we neither pad windows nor combine text from different
documents. Table~\ref{tab:train-data} summarizes the resulting training sets.
\paragraph{Settings}
All predictors use the same settings: Adam~\cite{kingma2015adam}, batch size 8{,}192, 15 epochs.
\begin{table}[htbp]
\centering
\small
\caption{Predictor training per model: window length, number of training
windows, mean training examples per predictor after the filtering in step 3 of
Section~\ref{sec:predictor-training} (Appendix~\ref{app:sampling}), and number of predictors.} 
\label{tab:train-data}
\setlength{\tabcolsep}{3pt}
\begin{tabular}{@{}lrrrr@{}}
      \toprule
      Model & Window & Windows & \shortstack[r]{Examples\\per layer} & Predictors \\
      \midrule
      Gemma 4 31B      & 16K & 300 & 201M & 9  \\
      Muse Glimmer 30B & 16K & 300 & 201M & 12 \\
      Kimi Linear 48B  & 16K & 300 & 190M & 6 \\
      Qwen4-35B-A3B    & 16K & 300 & 147M & 9 \\
      Qwen3-8B         & 16K & 300 & 208M & 35 \\
      \bottomrule
\end{tabular}
\end{table}
\subsection{PSA Configuration}
\label{sec:configs}  
One configuration is used for every model. 
By default PSA reads 12.5\% of the context in each gated layer; we also
report 20\% as a conservative setting. 
With exact refinement, the predicted candidate set is 2.75 times the final
selected set, and its size is chosen so that keys and values together cost the
same as reading the stated share.
A budget always means bytes read, and every method is compared at the same
budget.
  
\subsection{Baselines}
\label{sec:baselines}  
All baselines replace only the choice of keys; the gated layers are the
same.
\begin{itemize}
      \item \textbf{Dense}: the unmodified model. 
      \item \textbf{Exact top-$k$}: the keys with the highest true attention.
      It must read every key to choose, so it is a reference for selection
      quality, not a method.
      \item \textbf{Quest}~\cite{tang2024questqueryawaresparsityefficient}: scores 16-token pages from per-page
      bounds, using the current query. 
      \item \textbf{H2O}~\cite{zhang2023h2oheavyhitteroracleefficient}: permanently evicts the keys with the
      least accumulated attention.
      \item \textbf{SparDA}~\cite{fu2026spardasparsedecoupledattention}: predicts blocks of keys for the
      next layer from hidden states.
      \item \textbf{DSA indexer}~\cite{deepseekai2025deepseekv32pushingfrontieropen}: the learned index of
      DeepSeek Sparse Attention, which we train on each model (Gemma~4 for now).
\end{itemize}
\subsection{Quality Assessment}
\label{sec:quality} 
\paragraph{System level}
We measure next-token cross-entropy on held-out windows with and without
PSA and report the relative increase ($\Delta$loss).
For the comparison across context lengths, we add one window from each of 16 PG-19
books~\cite{rae2020compressive}, for 24 texts at 32K and 64K and 20 at 128K, and PSA decodes
the last 4{,}096 tokens.
The start of each window is read with full attention, as a prompt would be, 
and the loss is measured on the remaining tokens, which PSA decodes.
Confidence intervals come from per-window paired loss differences (PSA
minus dense loss on the same window).
\paragraph{Benchmarks}
RULER~\cite{hsieh2024rulerwhatsrealcontext}, HELMET~\cite{yen2025helmetevaluatelongcontextlanguage} and LongBench
v2~\cite{bai2025longbenchv2deeperunderstanding} test long prompts. 
For now, we run the benchmarks on Gemma~4. %
BFCL~\cite{bfcl2025} tests function calling, where errors in a name or an
argument are not forgiven; we focus on its multi-turn tasks because most
single-turn prompts are too short for PSA to act.
AIME~\cite{aime24,dekoninck2026matharena} tests long generation: we run the 90 problems of 2024 to 2026 with 4
samples each, so that PSA's errors can accumulate over thousands of
generated tokens.
\paragraph{Long-context evaluation and integrity checks}
At 16K tokens and above, the pre-softmax score tensor, with one score per
query head, query token and key token, does not fit in GPU memory.
In order to address that, PSA is evaluated with an equivalent kernel that
processes query tokens in tiles and keeps the layer-to-layer scores in
host memory.
At 512 and 2K tokens, where both run, the tiled kernel was checked against
the reference implementation.
As a further check, a budget that covers the whole context must reproduce
the dense loss.
\subsection{Speed Measurements}
\label{sec:speed-setup}
We time decoding of Gemma~4 31B at a 32K context on one NVIDIA H100 GPU with 80\,GB of
memory, with the cache either in GPU memory or in host memory.
With the cache in host memory, recently used keys are kept on the GPU.
Entries are copied from pinned host memory to the GPU at about 52--56\,GB/s.
For each gated layer and request, the GPU keeps the most recently used entries, up to twice the
layer's budget. After prefill, which is not timed, each measurement runs 8 warm-up steps and 16 timed
decode steps, and we report the median of 3 repetitions.
For each method we try the batch sizes that fit and report the best total decoding
throughput: the tokens generated per second, summed over all requests in the batch.

%% file: 5_results.tex
\section{Results}
\label{sec:results}
\providecommand{\pmv}[2]{#1{\scriptsize\,$\pm$\,#2}}
\providecommand{\nopm}[1]{#1\phantom{\scriptsize\,$\pm$\,0.00}}

Table~\ref{tab:generation} summarizes PSA's task scores on Gemma~4 31B.
No average shows a clear drop from dense attention, although some individual tasks do lose
accuracy (Table~\ref{tab:helmet_ruler}).

\begin{table}[t]
\centering
\small
\caption{Task scores of Gemma~4 31B with dense attention and with PSA on the full-attention
layers. \emph{Read}: share of the context read by the gated layers (\%); on BFCL and AIME,
averaged over generated tokens. Brackets are 95\% intervals.}
\label{tab:generation}
\setlength{\tabcolsep}{3pt}
\begin{tabular*}{\columnwidth}{@{\extracolsep{\fill}}lrrrr@{}}
\toprule
 & Dense & PSA & Difference & Read \\
\midrule
\multicolumn{5}{@{}l}{\emph{Base model, prompts up to 32K}} \\
RULER           & 87.7 & 87.2 & $-0.5$ [$-1.7$, $+0.7$] & 12.5 \\
HELMET          & 76.4 & 75.2 & $-1.2$ [$-3.6$, $+1.1$] & 12.5 \\
LongBench v2    & 48.6 & 49.5 & $+0.9$ [$-3.7$, $+5.5$] & 12.5 \\
\midrule
\multicolumn{5}{@{}l}{\emph{Instruction-tuned model}} \\
BFCL multi-turn & 59.5 & 57.8 & $-1.8$ [$-4.5$, $+0.8$] & 23.8 \\
AIME 2024--2026 & 89.7 & 91.9 & $+2.2$ [$0.0$, $+5.0$] & 32.4 \\
\bottomrule
\end{tabular*}
\end{table}

\subsection{Loss at Each Budget}
\label{sec:results-loss}
\begin{figure}[t]
\centering
\includegraphics[width=\columnwidth]{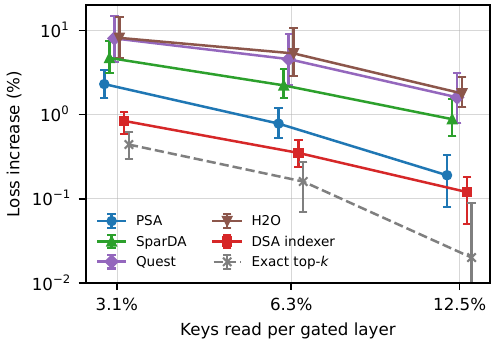}
\caption{Loss increase over dense attention on Gemma~4 31B at a 32K context (log scale; lower is
better). Bars are 95\% confidence intervals over 8 held-out windows; the interval for exact
top-$k$ at 12.5\% extends below zero. The intervals are listed in Table~\ref{tab:gemma-loss}.}
\label{fig:loss-budget}
\end{figure}

Figure~\ref{fig:loss-budget} compares methods on Gemma 4 31B at a 32K
context (values in Table~\ref{tab:gemma-loss}), when each gated layer reads the same number of keys.
At 12.5\% of the context, PSA raises the loss by 0.19\%, against 0.88\%
for SparDA, 1.60\% for Quest and 1.78\% for H2O.
Only the DSA indexer is lower, at 0.12\%.
The gap widens at smaller budgets: at 3.1\%, PSA raises the loss by 2.3\%
and Quest by 8.0\%.
The exact top-$k$ shows how much room is left: with perfect selection,
12.5\% of the keys costs nothing measurable.
In these loss experiments, the carried keys are ranked with the true scores of every key.
Ranking only the keys that were read, as the timed system does, gives 0.21\% [0.10, 0.34] at
12.5\%, a difference of $+0.02$ points [$-0.003$, $+0.052$].

Table~\ref{tab:window_trade} also applies PSA to the sliding-window layers.
Keeping half of each window takes the total read from 55.0\% to 34.9\%, while
halving the full-attention budget instead only reaches 51.2\% and loses more.

\begin{table}[t]
\centering
\caption{PSA on both layer types of Gemma~4 31B at 32K. Full-attention layers select
from the whole context; sliding-window layers select from their last 1024 tokens.
\emph{Dense} means PSA is not applied to that layer type. Total read covers all layers,
relative to the dense model. Brackets are 95\% bootstrap intervals over 8 held-out
windows.}
\label{tab:window_trade}
\small
\setlength{\tabcolsep}{4pt}
\begin{tabular}{llrl}
\toprule
\multicolumn{2}{c}{Tokens kept by PSA} & Total & Loss \\
\cmidrule(r){1-2}
Full-attn. & Sliding-win. & read (\%) & change (\%) \\
\midrule
\multicolumn{4}{l}{\emph{PSA on full-attention layers only}} \\
20\%   & Dense  & 59.5 & $+0.06$ [$-0.00$, $0.13$] \\
12.5\% & Dense  & 55.0 & $+0.19$ [$0.08$, $0.33$] \\
6.25\% & Dense  & 51.2 & $+0.78$ [$0.52$, $1.20$] \\
\midrule
\multicolumn{4}{l}{\emph{PSA on both layer types}} \\
20\%   & 50\%   & 39.4 & $+0.16$ [$0.05$, $0.33$] \\
\textbf{12.5\%} & \textbf{50\%} & \textbf{34.9} & $\mathbf{+0.28}$ [$0.16$, $0.46$] \\
12.5\% & 37.5\% & 29.8 & $+0.40$ [$0.23$, $0.67$] \\
12.5\% & 25\%   & 24.7 & $+0.74$ [$0.43$, $1.35$] \\
\bottomrule
\end{tabular}
\end{table}

\subsection{Loss at Longer Contexts}
\label{sec:results-long}
\begin{figure}[t]
\centering
\includegraphics[width=\columnwidth]{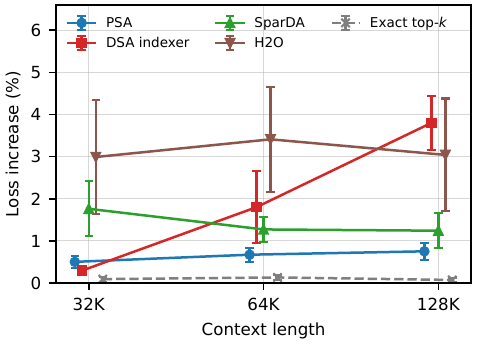}
\caption{Loss increase over dense attention on Gemma~4 31B when each full-attention layer reads
12.5\% of the context (lower is better). PSA is trained on 16K windows and the DSA indexer on 32K.
Bars are 95\% intervals over 24 texts (32K, 64K) and 20 texts (128K).}
\label{fig:loss-context}
\end{figure}

\textbf{PSA's predictors generalize to contexts eight times longer than those they were trained on.}
Every predictor is trained only on 16K-token windows and then used unchanged at 32K, 64K and 128K
(Figure~\ref{fig:loss-context} and Table~\ref{tab:long-context}).
With each gated layer reading 12.5\% of the context, PSA raises the loss by at most 0.75\% on all
three models at every length (on Muse Glimmer with exact refinement).
On Gemma~4 the increase is 0.50\% at 32K and 0.75\% at 128K, whereas that of the DSA indexer, trained
on longer 32K windows, grows from 0.29\% to 3.80\%.

At 32K, every method loses more on these texts than on the windows of Figure~\ref{fig:loss-budget}.
The added texts are all PG-19 books, which suggests that books are harder for sparse attention in
general: the loss also rises for exact top-$k$ and H2O, which have no trained predictor.

On Gemma~4 at 32K, the DSA indexer loses less than PSA, by $0.21 \pm 0.08$ points.
At longer contexts the order reverses: PSA is better by $1.13 \pm 0.84$ points at 64K and by
$3.04 \pm 0.60$ at 128K.
We trained the indexer on 32K windows, so this shows that it does not extend past its
training length as PSA does, not that DSA fails at 128K.
The exact top-$k$ loses at most 0.13\%, so most of PSA's loss comes from the predictions
rather than from the budget.

On Qwen4, which is already sparse, PSA reads 75\% fewer keys and values in the layers it controls
and loses less than the model's own indexer at that size (Appendix~\ref{app:qwen4}).
Over all layers the saving is 15 to 22\%, because most of what Qwen4 reads is outside these keys
and values.

\subsection{Decoding Speed}
\label{sec:results-speed}
Keeping the cache in host memory, with recently used keys on the GPU, lets
more requests share one GPU.
Table~\ref{tab:speed} compares every setting with the fastest dense one: Gemma~4 at a 32K
context with the full cache on the GPU, which peaks at nine requests and generates 235 tokens
per second.
With its cache in host memory, PSA serves 16 requests on the same GPU and generates 376, a
1.6$\times$ decoding speedup.
Most of the gain comes from batching: with its cache on the GPU, PSA also peaks at nine
requests and generates 267, a 1.1$\times$ speedup.
Offloading without sparsity does not help: dense attention then generates 45.

PSA decodes 14\% faster than the DSA indexer when both are offloaded.
It copies more data per step (0.42 against 0.27\,GB), but its copies finish while earlier
layers compute, whereas DSA must wait for the query.
Quest is slightly faster than PSA, but loses more at this budget (Table~\ref{tab:gemma-loss})
and scores lower on RULER (Table~\ref{tab:helmet_ruler}).

\begin{table}[t]
\centering
\small
\caption{Best decoding throughput of Gemma~4 31B at a 32K context on one H100, and the batch size that
reaches it. \emph{Speedup} is over dense attention with its cache in GPU memory.
Sparse methods read 12.5\% of the context in the full-attention layers.}
\label{tab:speed}
\begin{tabular*}{\columnwidth}{@{\extracolsep{\fill}}lrrr@{}}
\toprule
 & Batch & Tokens/s & Speedup \\
\midrule
\multicolumn{4}{@{}l}{\emph{Cache in GPU memory}} \\
Dense (baseline) & 9 & 235 & 1.0$\times$ \\
PSA   & 9 & 267 & 1.1$\times$ \\
DSA   & 9 & 267 & 1.1$\times$ \\
\midrule
\multicolumn{4}{@{}l}{\emph{Cache in host memory}} \\
Dense & 18 & 45 & 0.2$\times$ \\
DSA   & 15 & 329 & 1.4$\times$ \\
PSA   & 16 & 376 & 1.6$\times$ \\
Quest & 15 & 389 & 1.7$\times$ \\
\bottomrule
\end{tabular*}
\end{table}

\begin{table}[t]
\centering
\caption{Task scores of Gemma~4 31B at 32K. Full-attention layers read 12.5\% of the
context; sliding-window layers, where PSA is applied, read half of their 1024-token
window. Quest reads as many keys as PSA in the full-attention layers. Averages are
over tasks. Total read covers all layers, relative to dense, and includes the reads each method needs to choose its tokens.}
\label{tab:helmet_ruler}
\footnotesize
\setlength{\tabcolsep}{3pt}
\begin{tabular*}{\columnwidth}{@{\extracolsep{\fill}}lrrrr@{}}
\toprule
& & \multicolumn{2}{c}{PSA applied to} & \\
\cmidrule(lr){3-4}
& Dense & Full-attn. & Both layer & Quest \\
& & layers & types & \\
\midrule
\multicolumn{5}{@{}l}{\emph{HELMET (448 prompts)}} \\
Retrieval-augmented QA & 67.0 & 69.0 & 67.5 & 64.0 \\
In-context learning    & 88.3 & 84.7 & 85.2 & 83.7 \\
Long-document QA       & 66.0 & 62.0 & 66.0 & 62.0 \\
\textbf{Average}       & \textbf{76.4} & \textbf{75.2} & \textbf{75.2} & \textbf{72.5} \\
\addlinespace[2pt]
Total read (\%)        & 100.0 & 55.8 & 35.5 & 60.7 \\
\midrule
\multicolumn{5}{@{}l}{\emph{RULER (650 prompts)}} \\
Single needle            & 100.0 & 99.3 & 98.7 & 100.0 \\
Needle among distractors & 100.0 & 96.7 & 96.7 & 71.3 \\
Multiple needles         & 98.8  & 99.5 & 99.5 & 99.0 \\
Variable tracking        & 48.0  & 62.0 & 66.0 & 54.0 \\
Word counting            & 100.0 & 98.0 & 98.4 & 98.2 \\
Question answering       & 47.0  & 44.0 & 44.0 & 44.0 \\
\textbf{Average}         & \textbf{87.7} & \textbf{87.2} & \textbf{87.4} & \textbf{80.8} \\
Avg.\ w/o var.\ tracking & 91.0 & 89.3 & 89.1 & 83.0 \\
\addlinespace[2pt]
Total read (\%)          & 100.0 & 53.6 & 34.8 & 58.7 \\
\bottomrule
\end{tabular*}
\end{table}

\subsection{Long-context tasks}
We evaluate the Gemma~4 31B base model at 32K on
RULER~\cite{hsieh2024rulerwhatsrealcontext} (all 13 tasks, 50 prompts each) and on the HELMET
tasks~\cite{yen2025helmetevaluatelongcontextlanguage} that are scored automatically: four retrieval-augmented QA
tasks, four in-context learning tasks, and one long-document QA task. We omit HELMET's
fifth in-context learning task because its source dataset is no longer available. All
methods share the same dense prefill and decode greedily. On HELMET, the last 128
prompt tokens are also processed with PSA; on RULER, PSA starts after the first
generated token. Intervals are 95\% bootstrap intervals over prompts, paired with
dense.

Table~\ref{tab:helmet_ruler} shows that PSA keeps Gemma~4's task scores close to dense
while reading about a third of the keys and values. Applied to both layer types, PSA
scores 75.2 on HELMET against 76.4 for dense ($-1.2$ points, 95\% interval
[$-3.4$, $+1.1$]) and 87.4 on RULER against 87.7 ($-0.3$ [$-1.6$, $+0.9$]). Extending
PSA to the sliding-window layers cuts the total read from 54--56\% to 35--36\% with no
measurable change in the average score ($+0.0$ [$-1.6$, $+1.6$] on HELMET, $+0.2$
[$-0.6$, $+1.0$] on RULER).
RULER's average includes variable tracking, where the base model often copies the prompt
instead of answering. Without that task, PSA on both layer types scores 89.1 against 91.0
for dense ($-1.8$ [$-2.9$, $-0.8$]).
On the 109 LongBench v2 questions of up to 32K tokens, PSA on the full-attention layers scores 49.5
against 48.6 for dense ($+0.9$ [$-3.7$, $+5.5$]), too few questions to show a small difference.

Some tasks do lose accuracy. In-context learning drops by 3.1 points
[$-6.2$, $-0.1$], RULER's hardest distractor task (\texttt{niah\_multikey\_3}) by
8.0 [$-16.0$, $-2.0$], and frequent-word extraction by 3.3 [$-6.7$, $-0.7$].

PSA loses much less than Quest on RULER: on both layer types it scores 6.6 points higher
[$+4.8$, $+8.3$] while reading less (34.8\% against 58.7\%).
Most of the gap comes from needles among distractors: on \texttt{niah\_multikey\_3}, Quest
answers 30\% of the prompts and PSA 92\%.
On HELMET the difference is not clear ($+2.7$ [$-0.5$, $+5.7$]).

\subsection{Function Calling and Reasoning}
\label{sec:results-generation}
Table~\ref{tab:generation} reports accuracy on BFCL and AIME with the instruction-tuned
Gemma~4 31B; the predictors are still those trained on the base model.
Most contexts in these tasks are short, so the budget follows the context: the gated layers
read every key below 4K tokens, 20\% of them up to 16K, and 12.5\% above.
Neither shows a clear drop: the interval includes zero on BFCL and starts at zero on AIME.
We do not read the higher AIME score as an improvement.

\subsection{Ablation Study}
\label{sec:results-ablation}
We change one part of PSA at a time and measure the change in loss at equal bytes read.
Exact refinement and carry-over lower the loss in every setting reported here, while the benefit of
per-group budgets depends on the model.
\paragraph{Exact refinement}
Without refinement, PSA reads both the key and the value of every token that the predictor selects.
With it, PSA spends part of the same budget on extra candidate keys and reads values only for those
with the highest true scores.
On Muse Glimmer, refinement lowers the loss by $0.39 \pm 0.14$ points at 32K, $0.49 \pm 0.11$ at 64K
and $0.47 \pm 0.15$ at 128K.
Considering more candidates is thus worth more than reading a value for each of them.
\paragraph{Temporal carry-over}
Carry-over protects keys that mattered at the previous step but that the predictor ranks too low.
On Gemma~4 at 32K, carrying 1{,}024 keys instead of 32 lowers the loss by 0.15 points
[0.08, 0.23], even though the carried keys take slots from newly predicted ones.
\paragraph{Per-group budgets}
Per-group budgets give more keys to the KV groups that spread their attention widely. The simpler
alternative gives every group in a layer the same budget.
On Gemma~4 at 32K, equal budgets make no measurable difference ($+0.03$ points
[$-0.03$, $+0.10$], with a carry-over of 32 keys).
On Qwen3-8B at 16K, they raise the loss by 0.43 points with exact refinement and by 0.57 without it.
We therefore keep per-group budgets for all models.

%% file: 6_conclusion.tex
\section{Related Work}
\label{sec:related}
\paragraph{Selecting keys with the query}
Quest~\cite{tang2024questqueryawaresparsityefficient} scores pages of keys with per-page
bounds, and DSA~\cite{deepseekai2025deepseekv32pushingfrontieropen} scores every token with a
learned index. Both need the current query, so a layer's selection cannot start early.
\paragraph{Selecting keys early}
InfiniGen~\cite{lee2024infinigenefficientgenerativeinference} and
SparDA~\cite{fu2026spardasparsedecoupledattention} choose a layer's keys from the previous
layer's hidden states. We determine that attention scores are the first place in a layer
where the model computes how the current token relates to each cached token.
PSA uses the previous layer's attention scores, which the model has
already computed, to predict which keys the current layer will need.
It also carries forward keys that were important to the previous token in the
same layer, reducing prediction error and increasing temporal reuse.
\paragraph{Reusing or evicting}
H2O~\cite{zhang2023h2oheavyhitteroracleefficient} and
StreamingLLM~\cite{xiao2024efficientstreaminglanguagemodels} permanently remove
tokens from the cache. TidalDecode~\cite{yang2024tidaldecode} and
DELTA~\cite{zarch2026deltadynamiclayerawaretoken} reuse tokens selected in one
layer in later layers. PSA instead reuses important keys across consecutive
decode steps within the same layer, while retaining all cache entries and
simply skipping most reads for the current step.
Moreover, by offloading cache entries to host memory or slower and cheaper
memory, PSA reduces pressure on GPU memory capacity, which is another major
bottleneck alongside bandwidth for LLM inference.
\section{Limitations and Conclusion}
\label{sec:conclusion}
PSA still loses more than the exact top-$k$, so better predictors could lower
its loss without reading more.
It needs a minimum context, set on two models and assumed for the others. Task
accuracy and speed are measured only on Gemma~4.
On RULER, PSA scores within two points of dense attention and 6.6 points above
Quest, although a few tasks, such as finding a needle among many similar ones,
lose more.
PSA shows that attention scores already computed by one layer contain useful
information about which keys a later layer will need. Small predictors trained
on 16K-token windows preserve this signal at contexts of up to 128K, without
modifying the language model or maintaining an additional per-token index.
Temporal carry-over further protects keys that remain important across
consecutive decode steps in the same layer. Together, these mechanisms reduce
KV-cache traffic and allow the cache to reside in host or other lower-cost
memory while selected entries are prefetched to the GPU. On Gemma~4 31B, this
enables 1.6$\times$ the best dense-attention throughput on the same GPU while
keeping average RULER and HELMET scores within 1.2 points of dense attention.

%% file: 7_appendix.tex
\section{Full Loss Results}
\label{app:loss}
Tables~\ref{tab:gemma-loss} and~\ref{tab:long-context} give the values plotted in
Figures~\ref{fig:loss-budget} and~\ref{fig:loss-context}, and the results on Muse Glimmer and Kimi
Linear.

\begin{table}[h]
\centering
\small
\caption{Loss increase (\%) on Gemma 4 31B at a 32K context, with 95\%
confidence intervals over 8 held-out windows.
Including the sliding-window layers, which are read in full, and the first
full-attention layer, the model reads 49\%, 51\% and 55\% of the cache at
the three budgets.}
\label{tab:gemma-loss}
\setlength{\tabcolsep}{3pt}
\begin{tabular*}{\columnwidth}{@{\extracolsep{\fill}}lrrr@{}}
\toprule
\shortstack[l]{Keys read per\\gated layer} & 3.1\% & 6.3\% & 12.5\% \\
\midrule
PSA& 2.30 & 0.78 & 0.19 \\
& {\footnotesize [1.56, 3.41]} & {\footnotesize [0.52, 1.20]} & {\footnotesize [0.08, 0.33]} \\[3pt]
SparDA & 4.70 & 2.22 & 0.88 \\
& {\footnotesize [3.12, 7.46]} & {\footnotesize [1.57, 3.45]} & {\footnotesize [0.55, 1.53]} \\[3pt]
Quest& 8.02 & 4.55 & 1.60 \\
& {\footnotesize [4.26, 14.92]} & {\footnotesize [2.23, 8.94]} & {\footnotesize [0.79, 3.13]} \\[3pt]
H2O& 8.14 & 5.32 & 1.78 \\
& {\footnotesize [4.75, 14.58]} & {\footnotesize [2.85, 10.55]} & {\footnotesize [1.22, 2.80]} \\[3pt]
DSA indexer & 0.84 & 0.35 & 0.12 \\
& {\footnotesize [0.59, 1.07]} & {\footnotesize [0.24, 0.50]} & {\footnotesize [0.05, 0.18]} \\
\midrule
Exact top-$k$& 0.44 & 0.16 & 0.02 \\
& {\footnotesize [0.30, 0.62]} & {\footnotesize [0.07, 0.27]} & {\footnotesize [$-$0.04, 0.09]} \\
\bottomrule
\end{tabular*}
\end{table}

\begin{table}[h]
\centering
\footnotesize
\caption{Loss increase (\%) when each gated layer reads 12.5\% of the context, with 95\%
intervals over 24 texts (32K, 64K) and 20 texts (128K). \emph{Read}: keys and values read in
all layers, relative to dense attention. On Gemma~4, PSA is applied to the full-attention
layers only, or also to the sliding-window layers, which then read half of their window. Gemma~4 and Kimi Linear store one vector per token,
so exact refinement does not apply.}
\label{tab:long-context}
\setlength{\tabcolsep}{2pt}
\begin{tabular*}{\columnwidth}{@{\extracolsep{\fill}}lrrr@{}}
\toprule
 & \nopm{32K} & \nopm{64K} & \nopm{128K} \\
\midrule
\multicolumn{4}{@{}l}{\emph{Gemma 4 31B}} \\
PSA, full-attn. layers & \pmv{0.50}{0.14} & \pmv{0.67}{0.17} & \pmv{0.75}{0.20} \\
PSA, both layer types & \pmv{0.57}{0.14} & \pmv{0.72}{0.16} & \pmv{0.73}{0.19} \\
DSA indexer                & \pmv{0.29}{0.09} & \pmv{1.80}{0.86} & \pmv{3.80}{0.64} \\
SparDA                     & \pmv{1.76}{0.65} & \pmv{1.27}{0.29} & \pmv{1.24}{0.41} \\
H2O                        & \pmv{2.99}{1.35} & \pmv{3.41}{1.25} & \pmv{3.04}{1.34} \\
Exact top-$k$              & \pmv{0.09}{0.06} & \pmv{0.13}{0.05} & \pmv{0.07}{0.05} \\
\addlinespace[2pt]
Read, full-attn. (\%) & \nopm{53.2} & \nopm{40.7} & \nopm{32.2} \\
Read, both types (\%) & \nopm{33.9} & \nopm{29.0} & \nopm{25.6} \\
\midrule
\multicolumn{4}{@{}l}{\emph{Muse Glimmer 30B}} \\
PSA with refinement  & \pmv{0.34}{0.13} & \pmv{0.53}{0.17} & \pmv{0.42}{0.15} \\
PSA, no refinement   & \pmv{0.73}{0.25} & \pmv{1.02}{0.27} & \pmv{0.89}{0.29} \\
Exact top-$k$              & \pmv{$-$0.09}{0.06} & \pmv{$-$0.10}{0.04} & \pmv{$-$0.09}{0.04} \\
\addlinespace[2pt]
Read (\%) & \nopm{33.3} & \nopm{26.7} & \nopm{23.1} \\
\midrule
\multicolumn{4}{@{}l}{\emph{Kimi Linear 48B}} \\
PSA                        & \pmv{0.19}{0.07} & \pmv{0.22}{0.15} & \pmv{0.11}{0.06} \\
Exact top-$k$              & \pmv{0.07}{0.04} & \pmv{0.05}{0.03} & \pmv{0.03}{0.02} \\
\addlinespace[2pt]
Read (\%) & \nopm{36.9} & \nopm{31.2} & \nopm{28.2} \\
\bottomrule
\end{tabular*}
\end{table}

\section{Selecting Training Examples}
\label{app:sampling}
Step~3 of Section~\ref{sec:training} subsamples the uniformly sampled pairs to favor those that
receive high attention. Before this subsampling, we record the mean and variance of each head's
target scores over the uniform sample. We then select each example for each head with probability
\[
  p = \min\bigl(1,\exp(1.5\,(z-2.5))\bigr),
\]
where $z$ is the target score's $z$-score within its batch. We retain an example if any head
selects it. The retained examples receive no inverse-probability weighting; the
Kullback--Leibler term and the final per-head scale and shift in step~4 counteract the resulting
bias toward high scores.

\section{Minimum Context Length}
\label{app:min-context}
We predict the same 256 tokens after contexts of 512 to 16{,}000 tokens and compare PSA with
dense attention at each length. A length passes if the upper end of the 95\% interval of the
loss increase is at most 0.5\% there and at every longer length tested. This rule was fixed
before the results were read. Table~\ref{tab:min-context} gives the shortest length that passes.

\begin{table}[h]
\centering
\small
\caption{Shortest context, in tokens, from which PSA stays within 0.5\% of the dense loss.
Texts are LongBench-Pro windows and PG-19 books: 89 for Qwen3-8B and 87 for
Llama-3.1-8B~\cite{grattafiori2024llama3}.}
\label{tab:min-context}
\begin{tabular}{@{}lrrrr@{}}
\toprule
 & \multicolumn{2}{c}{Qwen3-8B} & \multicolumn{2}{c}{Llama-3.1-8B} \\
\cmidrule(lr){2-3}\cmidrule(l){4-5}
Context read & 12.5\% & 20\% & 12.5\% & 20\% \\
\midrule
With exact refinement    & 2{,}048 & 1{,}024 & 12{,}288 & 4{,}096 \\
Without exact refinement & 4{,}096 & 1{,}536 & 16{,}000 & 3{,}072 \\
\bottomrule
\end{tabular}
\end{table}

We use the most demanding value at each budget for every model: 4K tokens at 20\% and 16K
at 12.5\%. We did not measure these limits on the other models.

\section{Implementation Notes}
\label{app:notes}
\paragraph{Carry-over ranking}
PSA carries over keys that received high attention in the same layer at the
previous decode step. For the loss experiments, we rank these keys using a softmax over all
keys, which a deployed system would not have. Instead, a deployed system ranks
them using only the keys actually read. This change in ranking changes the
loss on Gemma~4 at 32K by $+0.02$ points [$-0.00$, $+0.05$].
The benchmarks and timings use the deployable ranking.
\paragraph{Quest}
Query heads that share keys choose one common set of pages. The authors' code lets each head
choose its own, which lost more and read more in our test on Llama-3.1-8B.
\paragraph{Token-level SparDA}
A version of SparDA that we built to choose single tokens loses less than PSA on Gemma~4
(0.17 to 0.21\%). It must score every key, and because Gemma~4 stores the key and value as one
vector, it reads the whole cache.
\paragraph{H2O}
It is computed from the dense model's attention, which favors it.

\section{PSA on a Sparse Model}
\label{app:qwen4}
Qwen4 selects 2{,}048 tokens in each indexed layer.
We keep that selection and use PSA to choose fewer tokens within it.
Table~\ref{tab:qwen4-full} shows that PSA with exact refinement loses less than the model's own
indexer at both sizes and all three lengths, by 0.21 to 0.54 points.
PSA controls the nine indexed layers after the first, whose cache grows with the context, and
reads 75\% or 87.5\% fewer keys and values there.
Over all layers the model reads 15 to 26\% less, because PSA does not reduce the indexer or the
fixed-size states of the linear layers.

\begin{table}[h]
\centering
\footnotesize
\caption{Loss increase (\%) over the unmodified Qwen4-35B-A3B when its indexed layers read
fewer than their usual 2{,}048 tokens. Percentages are the reduction in keys and values read in
the nine layers that PSA controls.}
\label{tab:qwen4-full}
\setlength{\tabcolsep}{2pt}
\begin{tabular*}{\columnwidth}{@{\extracolsep{\fill}}lrrr@{}}
\toprule
 & \nopm{32K} & \nopm{64K} & \nopm{128K} \\
\midrule
\multicolumn{4}{@{}l}{\emph{512 tokens per layer (75\% fewer)}} \\
PSA with refinement & \pmv{0.07}{0.13} & \pmv{0.21}{0.17} & \pmv{0.11}{0.14} \\
PSA, no refinement  & \pmv{0.11}{0.11} & \pmv{0.32}{0.16} & \pmv{0.18}{0.17} \\
Qwen4's own indexer       & \pmv{0.35}{0.16} & \pmv{0.49}{0.19} & \pmv{0.32}{0.16} \\
Exact top-$k$             & \pmv{$-$0.12}{0.08} & \pmv{$-$0.06}{0.12} & \pmv{$-$0.13}{0.10} \\
\midrule
\multicolumn{4}{@{}l}{\emph{256 tokens per layer (87.5\% fewer)}} \\
PSA with refinement & \pmv{0.57}{0.23} & \pmv{0.94}{0.28} & \pmv{0.77}{0.26} \\
PSA, no refinement  & \pmv{0.70}{0.20} & \pmv{1.16}{0.31} & \pmv{1.00}{0.30} \\
Qwen4's own indexer       & \pmv{1.02}{0.27} & \pmv{1.39}{0.36} & \pmv{1.32}{0.33} \\
Exact top-$k$             & \pmv{$-$0.02}{0.15} & \pmv{0.18}{0.13} & \pmv{$-$0.05}{0.13} \\
\bottomrule
\end{tabular*}
\end{table}